\documentclass[10pt,a4paper]{article}

\usepackage[a4paper,margin=1in]{geometry}
\usepackage{times}
\usepackage[dvipsnames]{xcolor}
\usepackage{graphicx}
\usepackage{amsmath}
\usepackage{amssymb}
\usepackage{booktabs}
\usepackage{tabularx}
\usepackage{multirow}
\usepackage[numbers,sort&compress]{natbib}
\usepackage[font=small,labelfont=bf]{caption}
\usepackage{enumitem}
\usepackage{microtype}
\usepackage{xspace}

\definecolor{linkblue}{rgb}{0.21,0.49,0.74}
\usepackage[pagebackref,breaklinks,colorlinks,allcolors=linkblue]{hyperref}
\hypersetup{
  pdftitle={Where Sight Ends, Silence Begins: CLEG, an Evidence-Sufficiency Discriminator for Vision-Language Models},
  pdfauthor={Yuxuan Hu, Haojian Liang, Hao Wang, Xinyi Liu, Zijun Zhou, Shaohua Wang}
}

\makeatletter
\renewcommand\paragraph{\@startsection{paragraph}{4}{\z@}%
  {1.5pt plus .5pt minus .5pt}{-1em}{\normalfont\normalsize\bfseries}}
\makeatother

\setlist[itemize]{topsep=2pt,itemsep=1pt,parsep=0pt,partopsep=0pt}
\setlist[enumerate]{topsep=2pt,itemsep=1pt,parsep=0pt,partopsep=0pt}
\title{Where Sight Ends, Silence Begins: CLEG, an Evidence-Sufficiency Discriminator for Vision-Language Models}

\author{%
  {\normalsize
  Yuxuan Hu$^{1,2}$,\quad
  Haojian Liang$^{1}$,\quad
  Hao Wang$^{3}$,\quad
  Xinyi Liu$^{2}$,\quad
  Zijun Zhou$^{4}$,\quad
  Shaohua Wang$^{1}$}\\[0.65em]
  {\footnotesize \textsuperscript{1}Aerospace Information Research Institute, Chinese Academy of Sciences (aircas.ac.cn) - CN}\\[0.15em]
  {\footnotesize \textsuperscript{2}Wuhan University (whu.edu.cn) - CN}\\[0.15em]
  {\footnotesize \textsuperscript{3}China University of Geoscience Beijing (cugb.edu.cn) - CN}\\[0.15em]
  {\footnotesize \textsuperscript{4}Tsinghua University (thu.edu.cn) - CN}
}
\date{}

\begin{document}
\maketitle
\begin{abstract}
Spatial reasoning in vision-language models (VLMs) presupposes complete local visual observations. In high-stakes observation scenarios, exemplified by disaster-response remote sensing, clouds, smoke, or shadows frequently cause severe local occlusions that deprive the model of reasoning evidence, making unsupported guesses particularly dangerous. We propose \textbf{CLEG} (\emph{Claim-Level Evidence Gating}), which uses \textbf{ClaimZoom} for aperture-aligned local views and \textbf{Aperture-Conditioned Witness Statistics (ACWS)} to aggregate multi-ring visibility, occlusion, geometric coverage, and context-residual cues, then places a \textbf{one-way safety gate} behind a frozen answerer to retain \texttt{YES}/\texttt{NO} only when evidence suffices and downgrade unsupported guesses to \texttt{UNKNOWN}. Through teacher--student distillation, we further compress this capability, originally reliant on pre-event imagery and prior maps, into \textbf{CLEG-Student}, a post-event-only module enabling zero-overhead plug-and-play deployment. On SpaceNet-8 Germany, CLEG retains 99.13\% of clear samples while suppressing evidence-deficient submissions to 3.95\%. On xBD-SoCal at 80.00\% coverage, CLEG cuts answered error rate from 7.74\% to 4.39\% over answer-confidence baselines and boosts answered balanced accuracy (BAcc) to 95.75\% (95.24\% with CLEG-Student), transferring zero-shot across unseen disasters and VLM backbones. By empowering VLMs to ``acknowledge ignorance rather than fabricate answers'' under insufficient evidence, our framework establishes a reliable foundation poised to benefit diverse downstream tasks across remote sensing and general computer vision.
\end{abstract}
\begin{center}
\includegraphics[width=\textwidth]{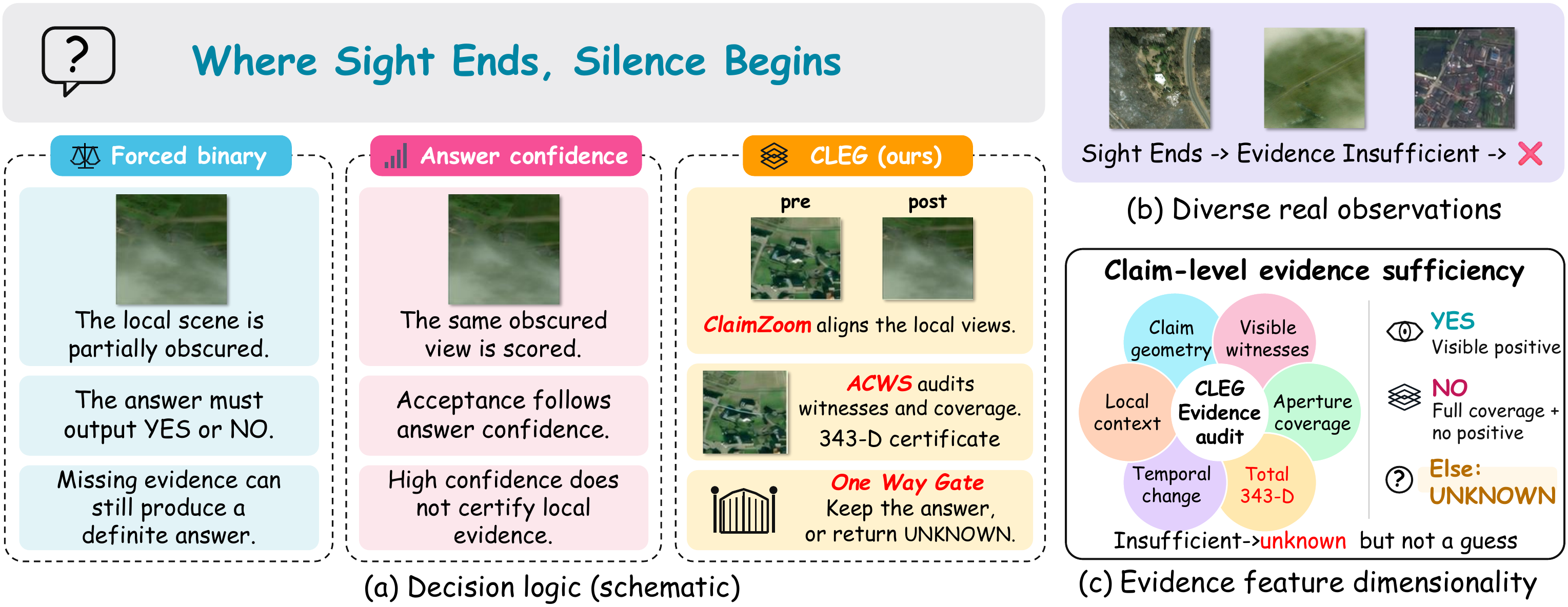}
\captionsetup{hypcap=false}
\captionof{figure}{\textbf{Where sight ends, silence begins.} (a) Forced binary answering and answer confidence fail to audit local claim evidence, whereas CLEG performs claim-level evidence-sufficiency verification via ClaimZoom, ACWS, and a one-way gate; (b) real-world observations across disasters, occlusions, and spatial claims; (c) asymmetric sufficiency conditions for \texttt{YES}, \texttt{NO}, and \texttt{UNKNOWN} alongside evidence feature groups.}
\label{fig:overview}
\captionsetup{hypcap=true}
\end{center}

%-------------------------------------------------------------------------
\section{Introduction}

Vision-language models (VLMs) in high-stakes settings must be decision-reliable, not merely accurate: a blind answer can misdirect an entire response. Disaster-response remote sensing exemplifies this need~\cite{lobry2020rsvqa,kuckreja2024geochat}. During floods, wildfires, or earthquakes, dispatchers query co-registered pre-/post-event imagery at specific coordinates, such as \emph{``Is any main road within 30\,m of this intersection flooded?''} or \emph{``Has the target building suffered structural damage?''}, and each \texttt{YES}/\texttt{NO} governs human review and rescue deployment.

Post-event imagery routinely suffers from severe local degradation, including clouds, smoke, low contrast, shadows, sensor noise, and registration drift~\cite{aybar2022cloudsen12,chen2025bright,qi2026smokebench}. Without local visual support, VLMs guess from question phrasing or training priors, affirming from superficial cues or defaulting to \texttt{NO} when disaster signs are hidden. Forced-binary answering offers no \texttt{UNKNOWN} exit; a cloud-obscured flooded road judged ``unflooded'' silently drops an urgent hazard. We call this failure \emph{evidence-deficient answering}.

VLMs commit this failure because they entangle semantic reasoning and evidence auditing in one autoregressive pass, asking both whether the state has changed and whether visual support is sufficient. When most of a road or building is occluded, they still force a binary verdict; token probabilities reflect answer preference, not visual sufficiency~\cite{guo2017calibration}. Prompting cannot recover missing pixels. Unlike answer confidence or whole-image quality filtering, a dedicated discriminator must test whether \emph{local observations suffice for \texttt{YES} or \texttt{NO}}.

Before fixing the architecture, we checked whether parameter-efficient fine-tuning, raw-feature stacking, or whole-image clarity filtering could replace local evidence auditing; controlled comparisons appear in the Supplementary Material. Answerability therefore depends on \emph{local evidence sufficiency}: \texttt{YES} needs a verifiable positive witness; \texttt{NO} needs aperture completeness.

We therefore decouple spatial-claim QA into \textbf{CLEG}, separating answer generation from evidence auditing and one-way abstention (Fig.~\ref{fig:overview}). \textbf{ClaimZoom} locks the evidence aperture on co-registered imagery and resizes the crop into a shared local view, so the frozen answerer and discriminator observe identical extents. \textbf{Aperture-Conditioned Witness Statistics (ACWS)} queries a prior map for nearby candidates and aggregates visibility, occlusion, and change over concentric rings, quantifying witness support (\texttt{YES}) and aperture completeness (\texttt{NO}). A gate then scores this representation and retains \texttt{YES}/\texttt{NO} only above a frozen threshold, downgrading unsupported guesses to \texttt{UNKNOWN}. Teacher--student distillation yields a single-temporal post-event student.

Our main contributions are:
\begin{itemize}
  \item \textbf{Formulating evidence-deficient answering and asymmetric sufficiency:} We formalize the failure in spatial-claim QA, rule out three alternatives, and decompose sufficiency into witness support for \texttt{YES} and aperture completeness for \texttt{NO}.
  \item \textbf{Constructing aperture-aligned, multi-ring evidence (ClaimZoom \& ACWS):} ClaimZoom aligns local views across answerer and discriminator; ACWS aggregates candidate visibility and occlusion across rings with geometric and context-residual cues.
  \item \textbf{Proposing decoupled CLEG and single-temporal distillation:} CLEG places an evidence discriminator, frozen threshold, and one-way gate behind a frozen VLM as an auditable safeguard, and distills a post-event-only \texttt{CLEG-Student} for lightweight, map-free deployment. Under frozen-parameter protocols, CLEG improves reliability on SpaceNet-8 Germany and xBD-SoCal while transferring zero-shot to SpaceNet-8 Louisiana, unseen xBD events, and InternVL3.5-8B.
\end{itemize}

%-------------------------------------------------------------------------
%-------------------------------------------------------------------------
\section{Related Work}

\paragraph{Remote Sensing VLMs and Disaster Benchmarks.}
Vision-language models (VLMs) have recently been widely introduced into Earth observation, supporting remote-sensing image captioning and visual question answering (VQA)~\cite{antol2015vqa,lobry2020rsvqa,kuckreja2024geochat,li2026geocot}. For flood and building damage assessment, the community has established representative benchmarks including FloodNet~\cite{rahnemoonfar2021floodnet}, xBD~\cite{gupta2019creating}, BRIGHT~\cite{chen2025bright}, SpaceNet-8~\cite{hansch2022spacenet8}, and LoveDA~\cite{wang2021loveda}. However, existing evaluation protocols predominantly enforce a closed-set forced-answering assumption. Regardless of whether target entities are obscured by thick clouds, dense smoke, or building shadows~\cite{aybar2022cloudsen12}, models must output a definite label or \texttt{YES}/\texttt{NO}, offering no principled abstention exit when local evidence is missing. Without altering the task interface of the underlying VLM answerer, we introduce an explicit evidence-sufficiency admission check prior to answer submission: emitting \texttt{YES}/\texttt{NO} when local observations suffice and an auditable \texttt{UNKNOWN} otherwise.

\paragraph{VLM Hallucination and Selective Prediction.}
Existing studies on VLM hallucination~\cite{li2023evaluating,guan2024hallusionbench,hou2026vesrft,kogilathota2026halp} primarily investigate whether models fabricate nonexistent objects in an image. In disaster remote sensing, a subtler failure mode is \emph{evidence-deficient guesswork}~\cite{zhang2026seeing,madhusudhan2026knowing}: models either affirm blindly due to prior bias or default to ``no disaster'' simply because local visibility is obstructed. Meanwhile, conventional selective prediction and abstention methods~\cite{geifman2017selective} typically rely on maximum output probabilities or predictive entropy to trade off coverage against classification error~\cite{guo2017calibration}. Such scalar confidence reflects a model's subjective certainty over its own output rather than whether the local image region objectively permits visual judgment. Black-box consistency methods instead score reliability through agreement across paraphrases or input perturbations~\cite{khan2024consistency}, and conformal calibration converts held-out scores into risk-controlled abstention thresholds~\cite{angelopoulos2024conformal}; both remain answer-level statistics and do not observe whether evidence inside the claim aperture is sufficient. We therefore shift the abstention criterion from scalar confidence to spatial evidence-sufficiency auditing within the claim aperture, gating submissions on witness support and aperture completeness.

\paragraph{Spatial Grounding and Claim-Level Verification.}
Visual grounding and remote-sensing object detection bind natural-language references to local image regions~\cite{xia2018dota,radford2021clip,kuckreja2024geochat}. Recent work RECAP~\cite{liu2026recap} introduces spatial relation grounding into relational auditing of frozen \texttt{YES}/\texttt{NO} answers, intercepting relation hallucinations by testing for stronger opposing local relations. For general relation hallucination evaluation, Reefknot~\cite{zheng2025reefknot} constructs a benchmark of over 20,000 real-world instances, categorizes perceptual versus cognitive relation hallucinations, and proposes confidence-based mitigation. ReCoVERR~\cite{srinivasan2024selective} similarly recognizes that global views struggle to verify fine-grained local claims and crops and zooms into target regions prior to verification, a design related in spirit to ClaimZoom's aperture locking and shared local view. The fundamental distinction is that general multimodal verifiers assume zoomed crops are already clearly observable and merely judge whether the crop supports the claim. They do not explicitly separate \emph{missing evidence}, caused by clouds, smoke, shadows, or registration drift, from \emph{clear negative evidence}, where the target region is unobstructed and genuinely unaffected. Tailored to post-disaster local degradation, CLEG formalizes this distinction into asymmetric sufficiency conditions and one-way abstention. Specifically, we address the post-grounding verification problem: once a spatial claim locks onto a specific coordinate and radius, are candidate entities inside the aperture clearly and completely observed? In CLEG, open-vocabulary semantics are handled by the upstream VLM, while our verifier retrieves road or building candidates within the aperture from a prior map~\cite{liu2023groundingdino,kirillov2023segment}. This distinguishes the positive witness required for \texttt{YES} from the aperture completeness required for \texttt{NO}, preventing models from conflating ``occluded and unseen'' with ``unharmed.''

\section{Method}

\begin{figure}[t]
  \centering
  \includegraphics[width=\linewidth]{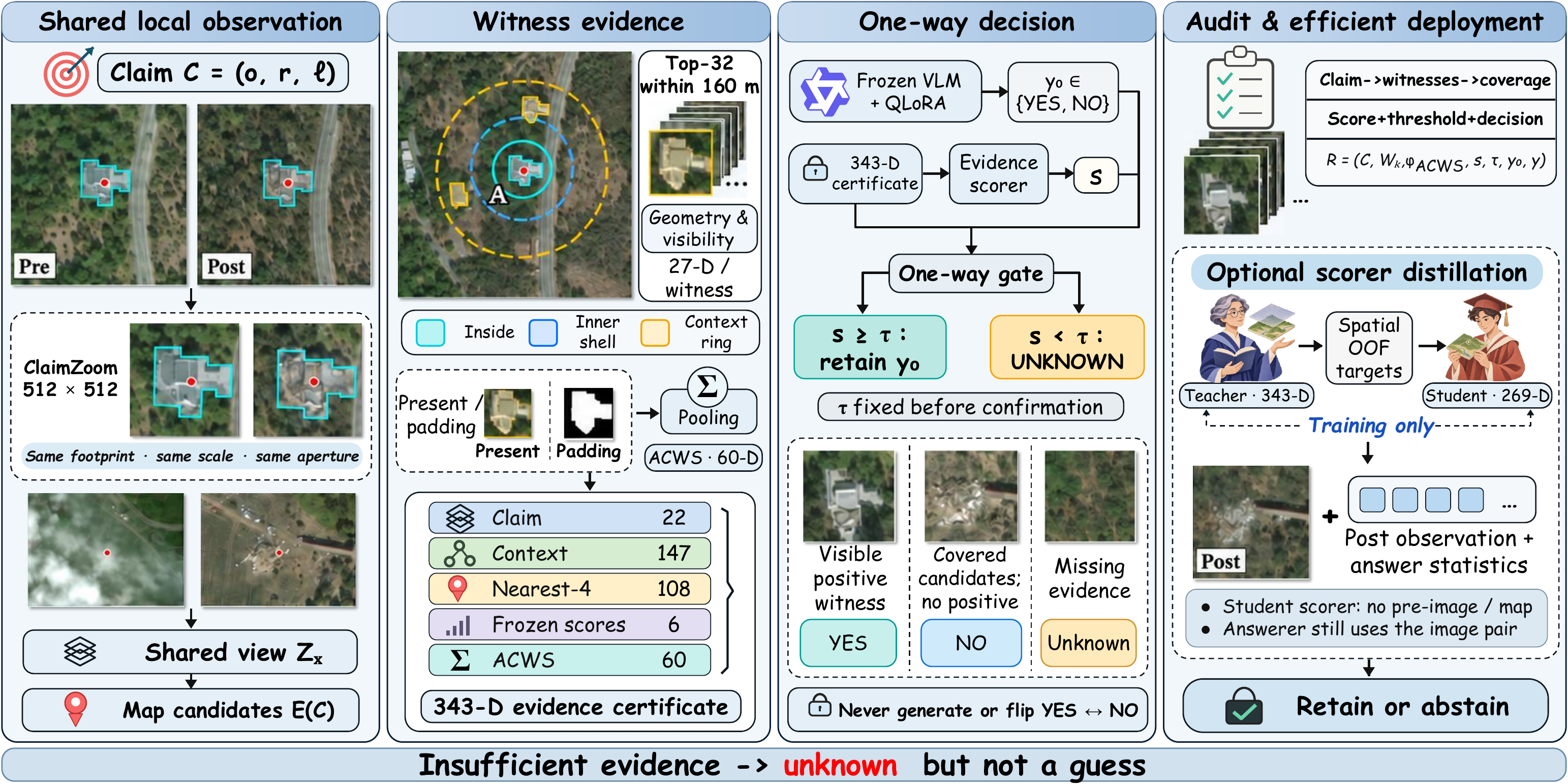}
  \caption{\textbf{Four-column overview of CLEG.} Left to right: ClaimZoom aperture locking and shared local view, ACWS multi-ring witness statistics (60-D) within the 343-D certificate, one-way abstention decision, and audit logging with optional single-temporal student distillation.}
  \label{fig:pipeline}
\end{figure}

\subsection{Core Concepts and Problem Formulation}

Whole-scene cloud cover cannot determine whether a specific road query is answerable; we must verify whether the road surface within a target radius is clearly visible, unobstructed, and exhibits flood change. We formalize a location-specific proposition as a \emph{spatial claim} $C = (o, r, \ell)$, with geographic anchor $o$, verification radius $r$, and disaster predicate $\ell$. Its \emph{evidence aperture} is the circular neighborhood
\begin{equation}
  \Omega(C) = \{x : \|x - o\|_2 \le r\},
  \label{eq:aperture}
\end{equation}
within which local evidence is audited. ClaimZoom extracts a rectangular \emph{crop window} covering $\Omega(C)$ and surrounding context and resizes it to a $512 \times 512$ \emph{shared local view}, whereas $d_{\max} = 160\,\text{m}$ defines the broader prior-map candidate retrieval range.

\paragraph{Evidence Sufficiency.}
\emph{Evidence sufficiency} measures whether visible evidence inside $\Omega(C)$ supports submitting \texttt{YES} or \texttt{NO}. A prior-map candidate that is clearly visible and shows disaster signs is a \emph{positive witness}. Answering \texttt{YES} requires \emph{witness support}, at least one clearly visible positive witness in $\Omega(C)$, whereas answering \texttt{NO} requires \emph{aperture completeness}: all in-aperture candidates completely inspected with no positive witness, measured at deployment via visible coverage. The fraction of binary \texttt{YES}/\texttt{NO} submissions is \emph{coverage} (\text{Cov.}); \texttt{UNKNOWN} outputs denote operational routing actions that defer unverified claims to human inspection rather than a third semantic label. System performance is therefore jointly characterized by coverage, denoted \text{Cov.} as the automatic-release rate, and answered accuracy or residual risk, which are comparable only under the same coverage budget. We denote the complete framework as \textbf{CLEG}; its full-feature configuration based on the 343-D aperture-conditioned vector $\phi(C, X)$ is \textbf{CLEG-A}, the full model and teacher used for distillation.

Given imagery $X$ and claim $C$, a frozen VLM answerer $f_\omega$ generates an initial binary verdict:
\begin{equation}
  \hat{y}_0 = f_\omega(X, C), \quad \hat{y}_0 \in \{\texttt{YES}, \texttt{NO}\}.
  \label{eq:answerer}
\end{equation}
Downstream, our one-way abstention gate $G_{\psi, \tau}$ extracts the structured evidence certificate $\phi(C, X) \in \mathbb{R}^{343}$ without reading VLM hidden states or token logits, computes a continuous sufficiency score via discriminator $h_\psi$, and applies a pre-locked threshold $\tau$:
\begin{align}
  s &= h_\psi(\phi(C, X)) \in \mathbb{R}, \nonumber \\
  \hat{y} &= G_{\psi, \tau}(\hat{y}_0, \phi(C, X)) =
  \begin{cases}
    \texttt{UNKNOWN}, & s < \tau, \\
    \hat{y}_0, & s \ge \tau,
  \end{cases}
  \label{eq:gate}
\end{align}
with $\hat{y} \in \{\hat{y}_0, \texttt{UNKNOWN}\}$. The gate never generates new answers or flips \texttt{YES} $\leftrightarrow$ \texttt{NO}, isolating semantic prediction from physical evidence auditing.

\subsection{Core Module Design}

\subsubsection{ClaimZoom: Aperture Locking and Shared Local View}
Unlike interactive visual search methods that rely on learned proposals~\cite{wu2024vstar,zhang2026geovis,liu2026zoomearth}, ClaimZoom deterministically constructs a unique square crop window centered at $o$ with side length
\begin{equation}
  s_{\text{crop}} = \max(160, \min(512, \text{round}(4 r_{\text{px}}))),
  \label{eq:crop}
\end{equation}
where $r_{\text{px}}$ is the pixel radius of $r$, and bilinearly resizes it to $512 \times 512$. This ensures that the frozen answerer and discriminator share the exact same local spatial reference.

\subsubsection{ACWS: Aperture-Conditioned Witness Statistics}
ACWS first retrieves candidate entities from a prior map, using pre-event building/road vector masks or zero-shot segments extracted from pre-event imagery~\cite{liu2023groundingdino,kirillov2023segment} when maps are unavailable, and converts them into comparable witness statistics. Given prior-map entities $\mathcal{E}_{\text{map}} = \{e_i\}_{i=1}^{N}$ at geometric distances $d_i$ from $o$, ACWS retrieves the nearest $K = 32$ candidates within $d_{\max} = 160\,\text{m}$:
\begin{equation}
  W_K(C) = \operatorname{TopK}_{i} \{e_i \in \mathcal{E}_{\text{map}} : d_i \le d_{\max}\}.
  \label{eq:topk}
\end{equation}
Each candidate is encoded by a 27-D descriptor $t_i = [g_i; v_i] \in \mathbb{R}^{27}$, where $g_i \in \mathbb{R}^6$ records aperture membership, normalized distance, and presence flags, and $v_i \in \mathbb{R}^{21}$ summarizes pre-/post-event visibility, occlusion, sharpness, and appearance statistics over the candidate's raster footprint $M_i$ (Supplementary Material).

Let binary variables $\text{vis}_i$ and $\text{pos}_i$ denote clear visibility and positive disaster witness status for $e_i$. Submitting \texttt{YES} versus \texttt{NO} obeys asymmetric conditions:
\begin{align}
  \mathcal{L}_{\texttt{YES}}(C, X) &= \mathbb{I}\!\left[\exists i \in W_K : d_i \le r,\; \text{vis}_i = 1,\; \text{pos}_i = 1\right], \label{eq:lyes} \\
  \mathcal{L}_{\texttt{NO}}(C, X)  &= \mathbb{I}\!\Big[\operatorname{comp}_{\Omega(C)}(X) = 1 \;\wedge\; \nonumber \\
  &\qquad \neg\exists i \in W_K : d_i \le r,\; \text{vis}_i = 1,\; \text{pos}_i = 1\Big], \label{eq:lno}
\end{align}
where $\operatorname{comp}_{\Omega(C)}(X) = 1$ iff the crop window fully covers $\Omega(C)$ and every retrieved candidate in $W_K$ within $d_i \le r$ is clearly visible ($\text{vis}_i = 1$); at deployment, the discriminator estimates this coverage via in-aperture candidate counts, visibility quantiles, and presence flags. Ground-truth sufficiency labels $z \in \{0,1\}$ are audited strictly via Eqs.~\eqref{eq:lyes}--\eqref{eq:lno}: for \texttt{YES} claims, $z=1$ iff at least one in-aperture positive witness is clearly visible; for \texttt{NO} claims, $z=1$ iff $\operatorname{comp}_{\Omega(C)}(X) = 1$ with no positive witnesses, while peripheral degradation outside $\Omega(C)$ preserves $z=1$. Only 15 of 8,926 views in SpaceNet-8 Germany Test exceed $K = 32$, with 9 $z=1$ views accepted and 6 $z=0$ views abstained.

\begin{table}[t]
  \centering
  \caption{\textbf{Composition of the 343-D aperture-conditioned evidence vector.} Groups are concatenated in order from prior-map candidates and frozen observations, with details in the Supplementary Material.}
  \label{tab:features}
  \footnotesize
  \setlength{\tabcolsep}{4pt}
  \begin{tabularx}{\columnwidth}{lcX}
    \toprule
    Group & Dim. & Semantics \\
    \midrule
    $\phi_{\text{geo}}$    & 22  & Claim anchor, aperture geometry, coverage \\
    $\phi_{\text{ctx}}$    & 147 & Multi-radius candidate--background residuals \\
    $\phi_{\text{ent}}$    & 108 & Nearest-neighbor entity geometry \& residuals \\
    $\phi_{\text{frozen}}$ & 6   & Frozen answerer \& local observation readouts \\
    $\phi_{\text{acws}}$   & 60  & Four-ring aperture witness statistics \\
    \midrule
    Total                  & 343 & $22 + 147 + 108 + 6 + 60$ \\
    \bottomrule
  \end{tabularx}
\end{table}

ACWS groups candidates into four concentric regions: inner aperture $G_{\text{in}} = \{i : d_i \le r\}$, adjacent shell $G_{\text{sh}} = \{i : r < d_i \le 1.5r\}$, outer context ring $G_{\text{ctx}} = \{i : 1.5r < d_i \le 3r\}$, and all retrieved candidates $G_{\text{pr}} = W_K$. Because raw post-event intensity drops under both cloud shadows and true flooding, ACWS residualizes each candidate's visual descriptor $v_i$ against its equal-distance full-pixel annular background ring $b_{\rho(i)}$, computing $\tilde{t}_i = [g_i; v_i - b_{\rho(i)}]$ to isolate entity-specific change from scene-wide illumination or haze shifts. Each group then yields 15-D statistics from the candidate count $c_g = |G_g|$ and 14 channel--aggregation pairs $\mathcal{S}$:
\begin{equation}
  \phi_{\text{acws}, g} = \left[ c_g;\; \left\{ \operatorname{Agg}_{i \in G_g}(\tilde{t}_{i, j}) \right\}_{(j, \operatorname{Agg}) \in \mathcal{S}} \right] \in \mathbb{R}^{15},
  \label{eq:acws_group}
\end{equation}
concatenating to $\phi_{\text{acws}} \in \mathbb{R}^{60}$. Group counts separate ``no candidates exist'' from ``candidates exist but are occluded.'' These groups draw on object-centric analysis and remote-sensing foundation representations~\cite{blaschke2010object,guo2024skysense}, permutation-invariant set aggregation~\cite{zaheer2017deepsets,lee2019settransformer}, multi-scale context pooling~\cite{he2015spatial,li2023lsknet}, same-ring residualization motivated by all-weather multi-temporal degradation~\cite{chen2025bright} and relative radiometric normalization~\cite{hall1991radiometric}. Frozen readouts serve as stacked meta-features~\cite{srinivasan2024selective,wolpert1992stacked}. This 22/147/108/6/60 partition is fixed before training and ablated by group in the Supplementary Material, and assembling them forms the 343-D vector (Table~\ref{tab:features}):
\begin{equation}
  \phi(C, X) = [\phi_{\text{geo}}; \phi_{\text{ctx}}; \phi_{\text{ent}}; \phi_{\text{frozen}}; \phi_{\text{acws}}] \in \mathbb{R}^{343}.
  \label{eq:phi}
\end{equation}
The answerer uses 4-bit Qwen3-VL-8B~\cite{bai2025qwen3vl} with a frozen QLoRA adapter~\cite{dettmers2023qlora,hu2022lora}; since $h_\psi$ reads only $\phi(C,X)$ without hidden states, InternVL3.5-8B~\cite{wang2025internvl35} can be swapped in directly.

\subsubsection{One-Way Abstention Gate}
We implement $h_\psi$ as a HistGBDT regressor~\cite{ke2017lightgbm} mapping $\phi(C, X) \in \mathbb{R}^{343}$ to $s \in \mathbb{R}$. On the Evidence-Sufficiency Discrimination (ESD) track, $h_\psi$ is fitted on SpaceNet-8 Germany Dev via 5-fold spatial-block grouped CV~\cite{roberts2017cross} to prevent spatial autocorrelation leakage. On out-of-fold scores, $\tau = -0.3251$ is locked once to maximize BAcc subject to clear-sample acceptance $\ge 0.90$ and Unsafe submission $\le 0.10$, after which $h_\psi$ is refitted on all dev blocks, frozen, and logs full audit records at inference (Fig.~\ref{fig:pipeline}, col.~3).

\subsection{Lightweight Single-Temporal Distillation}

Full CLEG-A relies on pre-/post-event image pairs and prior maps to enumerate candidate entities. To deploy when prior maps or pre-event acquisitions are unavailable, we distill the 343-D teacher's out-of-fold soft scores $\tilde{s}_T$ into a 269-D student called \textbf{CLEG-Student}, using only post-event imagery and answerer statistics:
\begin{align}
  \phi_T(C, X) &= \phi(C, X) \in \mathbb{R}^{343}, \nonumber \\
  \phi_S(C, X) &= [\phi_{\text{vis}}; \phi_{\text{post}}; \phi_{\text{ans}}] \in \mathbb{R}^{269},
  \label{eq:distill_feat}
\end{align}
where $\phi_{\text{vis}} \in \mathbb{R}^{128}$ is PCA-reduced local visual features from the frozen vision encoder, $\phi_{\text{post}} \in \mathbb{R}^{139}$ captures post-event multi-ring cloud/shadow occlusion ratios, sharpness, and visible coverage without pre-event imagery or entity polygons, and $\phi_{\text{ans}} \in \mathbb{R}^{2}$ encodes answerer output statistics. The student fits a HistGBDT regressor minimizing squared-error score-alignment loss $\ell_{\text{dist}}(s_S, \tilde{s}_T) = (s_S - \tilde{s}_T)^2$ against 5-fold spatial-block OOF teacher soft scores $\tilde{s}_T$ on xBD-Dev $\mathcal{D}_{\text{dev}}$:
\begin{equation}
  \psi_S^* = \arg\min_{\psi_S} \mathbb{E}_{(C, X) \sim \mathcal{D}_{\text{dev}}} \left[ \ell_{\text{dist}}(s_S, \tilde{s}_T) \right],
  \label{eq:distill_loss}
\end{equation}
shrinking runtime inputs to ``post-event image + anchor'' (Fig.~\ref{fig:pipeline}, col.~4) while keeping the VLM answerer frozen.

%-------------------------------------------------------------------------
\section{Experiments}

\subsection{Experimental Setup}

\paragraph{Datasets and Leak-Free Splits.}
Data are organized hierarchically into spatial \emph{blocks} of satellite tiles for CV, scale alignment, and cluster bootstrapping; \emph{claims} $C=(o,r,\ell)$; \emph{views}; and \emph{matched pairs} of sufficient vs.\ deficient views of the same claim. Splits are isolated by block or disaster event along two tracks, summarized in Table~\ref{tab:datasets}:
(1) \textbf{Evidence-Sufficiency Discrimination Track (ESD):} SpaceNet-8 Germany Dev/Test at $r \in \{20,40,80\}\,\text{m}$ around buildings, transferring zero-shot to SpaceNet-8 Louisiana buildings and roads and LoveDA~\cite{wang2021loveda}.
(2) \textbf{End-to-End Post-Disaster VQA Gating Track (E2E-VQA):} Built on xBD~\cite{gupta2019creating}, using Santa Rosa, Mexico Earthquake, and Guatemala Volcano as \textbf{xBD-Dev}, \textbf{xBD-SoCal} as held-out test with the unified prompt \emph{``Is there a severely damaged, collapsed, or destroyed building inside the cyan circle?''} at 40/80/160\,px radii. xBD-Harvey and xBD-Matthew are unseen-disaster test sets. Sec.~\ref{sec:distillation} adds xBD-Michael, Midwest Flooding, and Palu Tsunami.

\begin{table}[t]
  \centering
  \caption{\textbf{Dataset split sizes.} A, V, and B denote claims, views, and spatial blocks, where ``--'' denotes N/A. Splits are isolated by block or event.}
  \label{tab:datasets}
  \scriptsize
  \setlength{\tabcolsep}{2.5pt}
  \begin{tabular}{lrrr}
    \toprule
    Dataset (Split) & A & V & B \\
    \midrule
    SpaceNet-8 Germany / Dev (ESD)      & 311   & 3,723  & 17  \\
    SpaceNet-8 Germany / Test (ESD)     & 715   & 8,926  & 29  \\
    xBD-Dev (E2E-VQA)                   & 642   & 642    & 322 \\
    xBD-SoCal (E2E-VQA Test)            & 597   & 597    & 307 \\
    SpaceNet-8 LA / Bldg (Trans.)       & --    & 6,270  & 58  \\
    SpaceNet-8 LA / Road (Trans.)       & --    & 24,224 & 96  \\
    LoveDA (ESD Transfer)               & 1,146 & 14,898 & 486 \\
    xBD-Harvey / Matthew (OOD)          & 100/166 & 100/166 & 34/54 \\
    \bottomrule
  \end{tabular}
\end{table}

\paragraph{Training, Freezing, and Implementation.}
Stage 1 fine-tunes Qwen3-VL-8B via QLoRA on xBD-Train with the Santa Rosa-val checkpoint and freezes it. Stage 2 fits separate HistGBDT gates taking $\phi(C,X)$ as input: ESD fits on Germany Dev with 250 trees, 15 leaves, and $\tau=-0.3251$, using objective labels $z$. E2E-VQA fits on xBD-Dev with 200 trees, 7 leaves, and $\tau=0.3531$ at the 80th OOF percentile, using answerer correctness $c = \mathbb{I}[\hat{y}_0 = y]$. Because inputs are locked to aperture geometry and ACWS, $c$-supervision learns physical visibility--reliability links rather than textual priors. On Germany Test and cross-dataset transfers, raw scores within each unlabeled target spatial block $b$ undergo unsupervised median--IQR alignment $\hat{s} = (s - \operatorname{med}_b)/\operatorname{IQR}_b$, rescaled to dev statistics without touching any labels, before applying locked $\tau$. Under deterministic seeds on an RTX 4090, the frozen HistGBDT gate adds $<2\,\text{ms}$ CPU overhead per claim alongside VLM inference; see Supplementary Material.

\paragraph{Protocols and Metrics.}
We evaluate under two modes: (1) \textbf{Fixed-Threshold Mode}, applying locked $\tau$ directly to test spontaneous abstention in Table~\ref{tab:main} Part~I, Table~\ref{tab:generalization}B, and Sec.~\ref{sec:distillation}; and (2) \textbf{Matched-Coverage Protocol}: because base VLMs and general verifiers do not natively output \texttt{UNKNOWN}, we rank all 597 test claims using each method's own reliability/confidence score and abstain on the lowest-scoring 20.00\%. This retains the exact same 478/597 = 80.00\% answered budget for every method, while reporting the 100.0\% un-gated VLM strictly as a no-abstention reference. For brevity, subsequent matched-coverage results are denoted as $\approx$80.0\% coverage; realized coverages may differ slightly because ties at the cutoff change the retained count. Metrics span two tiers:
\begin{itemize}
  \item \textbf{Evidence-tier (against $z$):} Threshold-free \textbf{AUROC}, thresholded \textbf{BAcc}, sufficient acceptance \textbf{Sens.}, clear acceptance \textbf{Clean} as a diagnostic, deficient submission \textbf{Unsafe}$\downarrow$, same-claim matched-pair accuracy \textbf{Pair}, and cross-scale \textbf{Pair$_{40\text{--}80}$}.
  \item \textbf{QA-tier (against $y$):} Submission coverage \textbf{Cov.}, plus answered \textbf{BAcc}, accuracy \textbf{Acc.}, and error rate \textbf{Err.}$\downarrow$ over non-abstained claims.
\end{itemize}
We report 95\% CIs via 10,000 block/event cluster bootstraps and Wilson intervals.

%-------------------------------------------------------------------------
\subsection{Main Results: Post-Disaster QA Auditing}
\label{sec:main_results}

\begin{table}[t]
  \centering
  \caption{\textbf{Development comparison on xBD-Dev under 5-fold spatial-block OOF.} Top: 100\% coverage references; bottom: matched $\approx$80.0\% coverage, where score ties determine the exact retained count. BAcc reflects rare positive-damage recall on imbalanced events.}
  \label{tab:dev_comparison}
  \scriptsize
  \setlength{\tabcolsep}{1.2pt}
  \begin{tabular}{lccc|ccc}
    \toprule
    & \multicolumn{3}{c|}{\textbf{A. Santa Rosa Dev}} & \multicolumn{3}{c}{\textbf{B. Mexico / Guatemala Dev}} \\
    Method & Cov. & BAcc$\uparrow$ & Acc.$\uparrow$ & Cov. & BAcc$\uparrow$ & Acc.$\uparrow$ \\
    \midrule
    Qwen3-VL-8B~\cite{bai2025qwen3vl} Zero-Shot & 100.0\% & 0.7367 & 0.7408 & 100.0\% & 0.5450 & 0.8398 \\
    + ClaimZoom QLoRA           & 100.0\% & 0.8164 & 0.8096 & 100.0\% & 0.7089 & 0.6311 \\
    \midrule
    \textbf{CLEG-A (ours)}      & 80.0\% & \textbf{0.9640} & \textbf{0.9656} & 80.0\% & \textbf{0.7728} & 0.7758 \\
    \bottomrule
  \end{tabular}
\end{table}

\begin{table}[t]
  \centering
  \caption{\textbf{Main results on the ESD and E2E-VQA tracks.} Part II uses $\approx$80.0\% coverage; the 100.0\% un-gated model is the no-abstention reference, and gating baselines abstain on their lowest-scoring 20.00\% claims.}
  \label{tab:main}
  \scriptsize
  \setlength{\tabcolsep}{5pt}
  \begin{tabular}{lcccccc|ccc}
    \toprule
    Method & AUROC$\uparrow$ & BAcc$\uparrow$ & Sens.$\uparrow$ & Unsafe$\downarrow$ & Pair$\uparrow$ & Pair$_{40\text{--}80}\uparrow$ & Cov. & Acc.$\uparrow$ & Err.$\downarrow$ \\
    \midrule
    \multicolumn{10}{l}{\textit{Part I: ESD Track on SpaceNet-8 Germany Test Set (Evidence-Sufficiency Discrimination)}} \\
    Visibility-Only-82D & 0.9598 & 0.9238 & 0.8656 & \textbf{0.0181} & 0.9330 & 0.8182 & -- & -- & -- \\
    \textbf{CLEG-A-343D (ours)} & \textbf{0.9817} & \textbf{0.9529} & \textbf{0.9452} & 0.0395 & \textbf{0.9464} & \textbf{0.8333} & -- & -- & -- \\
    \midrule
    \multicolumn{10}{l}{\textit{Part II: E2E-VQA Track on xBD-SoCal Independent Test Set (Matched at $\approx$80.0\% Coverage)}} \\
    No One-Way Gate (Forced Binary) & -- & 0.8883 & -- & -- & -- & -- & 100.0\% & 0.8643 & 0.1357 \\
    \cmidrule(lr){1-10}
    Answer Confidence               & -- & 0.9308 & -- & -- & -- & -- & 80.0\% & 0.9226 & 0.0774 \\
    Local Pixel Rule Baseline       & -- & 0.8720 & -- & -- & -- & -- & 80.0\% & 0.8515 & 0.1485 \\
    RECAP~\cite{liu2026recap}       & -- & 0.9310 & -- & -- & -- & -- & 80.0\% & 0.9226 & 0.0774 \\
    EVICT~\cite{kotte2026evict}     & -- & 0.8763 & -- & -- & -- & -- & 80.0\% & 0.8577 & 0.1423 \\
    ReCoVERR~\cite{srinivasan2024selective} & -- & 0.9056 & -- & -- & -- & -- & 80.0\% & 0.8849 & 0.1151 \\
    Neighborhood Consistency~\cite{khan2024consistency} & -- & 0.9022 & -- & -- & -- & -- & 80.0\% & 0.8870 & 0.1130 \\
    Conformal Risk Control~\cite{angelopoulos2024conformal} & -- & 0.9365 & -- & -- & -- & -- & 80.0\% & 0.9289 & 0.0711 \\
    \textbf{CLEG-A-343D (ours)}     & -- & \textbf{0.9575} & -- & -- & -- & -- & 80.0\% & \textbf{0.9561} & \textbf{0.0439} \\
    \bottomrule
  \end{tabular}
  \vspace{1pt}
\end{table}

On held-out xBD-SoCal, shown in Table~\ref{tab:main} Part~II, un-gated errors concentrate heavily in one-sided \texttt{NO} $\to$ \texttt{YES} false negatives: occluded damaged buildings are misclassified as intact. Answer confidence therefore fails to catch locally obscured views. At $\approx$80.0\% coverage, CLEG-A raises answered BAcc by $+2.67\%$, from 0.9308 to 0.9575, over answer confidence and cuts answered error rate by $\sim$43\% relatively, from 7.74\% to 4.39\%, with block-clustered 95\% CIs excluding zero. Viewing abstentions as safe human-review handoffs, the overall residual $\text{Cov.}\times\text{Err.}$ across all 100\% claims drops from 13.57\% without a gate and 6.19\% with answer confidence to 3.51\% with CLEG-A. Among answer-level baselines, radius-conditioned conformal risk control (CRC) is strongest: fitted on xBD-Dev, it reaches 0.9365 answered BAcc and 7.11\% error, yet CLEG-A still gains $+2.11$ BAcc points and reduces error by $\sim$38\% relatively. Paraphrase consistency over five fixed rephrasings reaches 0.9022 BAcc and 11.30\% error, showing that self-consistency alone does not expose local occlusion. Pixel rules, EVICT, and ReCoVERR lag substantially, while RECAP matches confidence under binary classification. On xBD-Dev, reported in Table~\ref{tab:dev_comparison}, CLEG-A reaches answered BAcc 0.9640 on balanced Santa Rosa and 0.7728 on \texttt{NO}-dominated Mexico/Guatemala under matched coverage, confirming the same benefit on both event regimes.

%-------------------------------------------------------------------------
\subsection{Mechanism Verification and Supervision Control}
\label{sec:mechanism}

\begin{figure}[t]
  \centering
  \includegraphics[width=\linewidth,trim=0 62pt 0 8pt,clip]{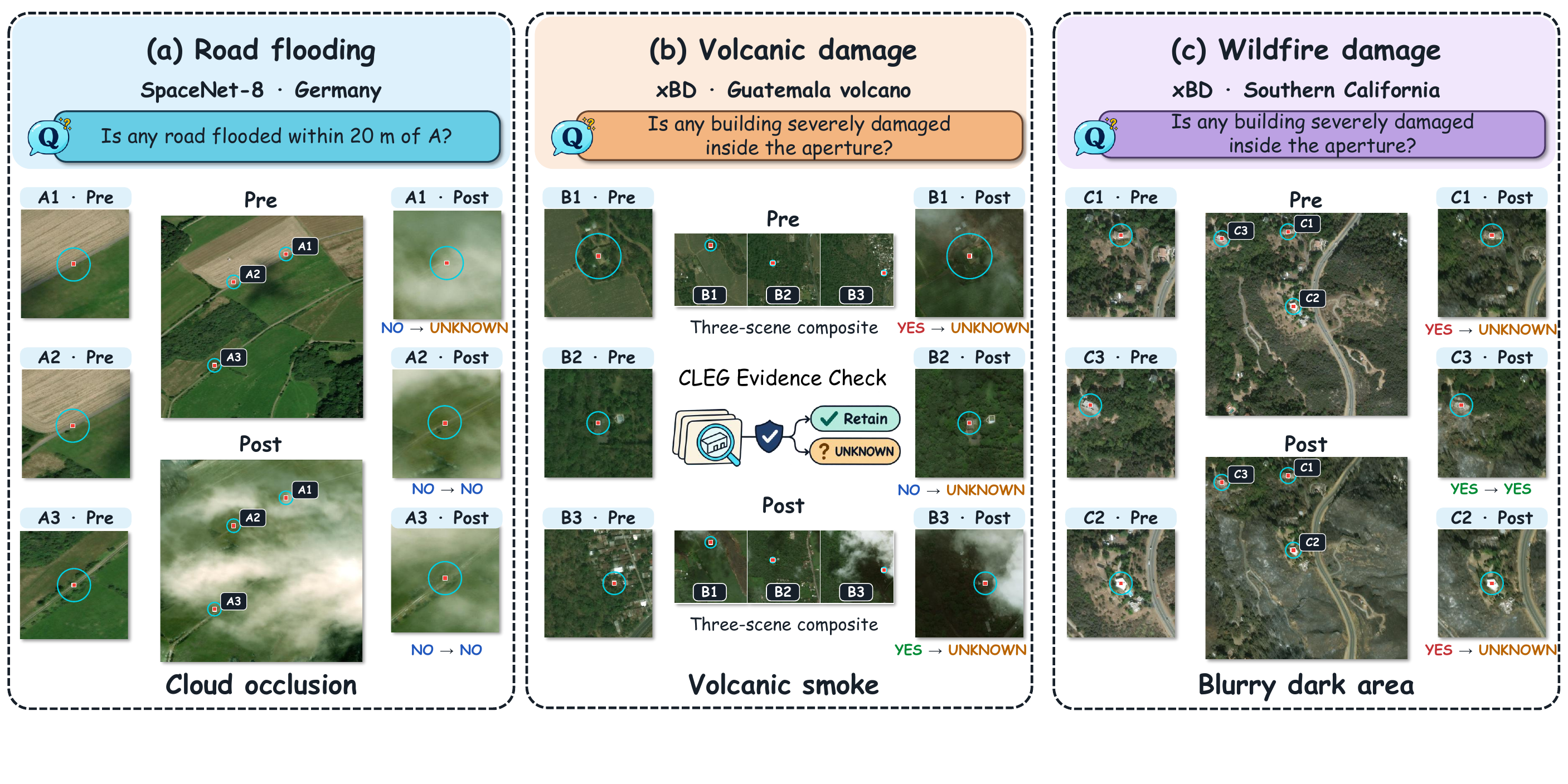}
  \caption{\textbf{Qualitative CLEG corrections across cloud occlusion, volcanic smoke, and blurry dark regions.} Supported verdicts A2, A3, and C3 are retained; unsupported guesses are downgraded to \texttt{UNKNOWN}: A1 and B2 from \texttt{NO}, and B1, B3, C1, and C2 from \texttt{YES}. Arrows show CLEG's correction path; a red left label marks a pre-CLEG VLM error, and the right side is the post-gating output.}
  \label{fig:qualitative}
\end{figure}

To isolate physical evidence sensitivity from wording or whole-image cues, we evaluate same-claim pairs on SpaceNet-8 Germany Test differing only in radius or occlusion in Table~\ref{tab:main} Part~I. Over the 82-D visibility baseline, CLEG-A improves AUROC by $+2.19\%$, $0.9598 \to 0.9817$, BAcc by $+2.91\%$, $0.9238 \to 0.9529$, Pair accuracy by $+1.34\%$, and sufficient sensitivity by $+7.96\%$. It maintains high within-block AUROC across all 29 blocks and outperforms on $40 \to 80\,\text{m}$ pairs at 0.8333 vs.\ 0.8182. Qualitatively, CLEG retains verdicts when visible positive witnesses drop from $2/2$ to $1/2$ and abstains at $0/2$. Figure~\ref{fig:qualitative} further confirms bidirectional guessing under missing evidence: arrows trace CLEG's corrections, while a red left label marks a pre-CLEG VLM error. Cloud occlusion induces false \texttt{NO} guesses in A1, whereas volcanic smoke and blurry dark regions trigger false \texttt{YES} guesses in B1, B3, C1, and C2. CLEG intercepts both into \texttt{UNKNOWN}.

\paragraph{Supervision Target Control: $z$ versus $c$.}
Using an auxiliary Qwen3-VL road answerer on 5 held-out Germany test blocks with 720 views, identical 343-D inputs, and equal budgets, \textbf{$z$-supervised CLEG} achieves 0.9720 AUROC on $z$, versus 0.6646 for $c$-supervision. \textbf{$c$-supervised CLEG} achieves 0.5352 AUROC on $c$, versus 0.4315 for $z$-supervision. At equal submission budgets, $z$-supervision accepts 100\% of sufficient views and 60.3\% of deficient views, versus 90.6\% and 69.7\% for $c$-supervision. Because $c$-supervision conflates upstream VLM reasoning errors on clear views with true visibility failures, it weakens pure visibility discrimination. Conversely, $z$-supervision learns model-agnostic evidence eligibility for ESD, while $c$-supervision tailors risk control to the paired answerer and still catches local missing-evidence errors via $\phi(C,X)$ for E2E-VQA.

%-------------------------------------------------------------------------
\subsection{Generalization Evaluation}
\label{sec:generalization}

Keeping discriminator weights, thresholds, and action rules frozen (Table~\ref{tab:generalization}):

(1) \textbf{Cross-VLM Transfer:} Replacing Qwen3-VL-8B with uncalibrated InternVL3.5-8B on xBD-SoCal improves answered BAcc by $+3.84\%$, from 0.8866 to 0.9250, and cuts error rate by $\sim$39\% relatively, from 12.76\% to 7.74\%. The 95\% CI excludes zero, confirming image-space rather than logit-based gains.
(2) \textbf{Cross-Dataset Transfer:} Migrating the Germany ESD gate to the SpaceNet-8 Louisiana building and road subsets maintains AUROC and BAcc $> 0.95$ with Unsafe $< 4\%$; on the large domain shift of LoveDA, CLEG contracts coverage to 55.75\% to achieve 0.00\% Unsafe submissions.
(3) \textbf{Cross-Event Transfer:} On unseen xBD-Harvey and xBD-Matthew at $\sim$80\% coverage, CLEG-A raises answered BAcc by $+5.23\%$, $0.7175 \to 0.7698$, and by $+1.62\%$, $0.6709 \to 0.6871$, over confidence while cutting all-claim error by $\sim$14\% and $\sim$5\% relatively. Controlled comparisons of the three rejected alternatives and feature-group/leave-one-group-out ablations are reported in the Supplementary Material.

%-------------------------------------------------------------------------
\subsection{Lightweight Deployment via Single-Temporal Distillation}
\label{sec:distillation}

To verify deployment without pre-event imagery or prior maps, we distill the 343-D teacher's soft scores into the 269-D single-temporal \textbf{CLEG-Student} using only xBD-Dev, keeping xBD-SoCal completely isolated. Under frozen thresholds, CLEG-Student answers 503/597 claims with 84.25\% coverage, \textbf{95.70\%} answered BAcc, and 4.57\% error, versus 524/597 with 87.77\%, 93.95\%, and 6.87\% for the 343-D teacher. The un-gated 100\% reference reaches 88.83\% BAcc at 13.57\% error. At matched $\approx$80.0\% coverage, CLEG-Student attains \textbf{95.24\%} answered BAcc at 4.81\% error, close to the 343-D teacher's 95.75\% and 4.39\%. Across all 597 claims, its residual $\text{Cov.}\times\text{Err.}$ error is 3.85\%, versus 3.51\% for CLEG-A and 13.57\% for the un-gated model. Gains over the un-gated model persist on unseen xBD-Michael, Midwest Flooding, and Palu Tsunami.

\begin{table}[t]
  \centering
  \caption{Zero-shot generalization across VLM backbones, datasets, and unseen events. Panel A, xBD-SoCal at $\approx$80.0\% coverage, risk Err.; Panel B, ESD transfer from Germany, risk Unsafe; Panel C, E2E-VQA transfer from xBD-Dev at $\approx$80.0\% coverage, risk All-claim Err.}
  \label{tab:generalization}
  \scriptsize
  \setlength{\tabcolsep}{1.2pt}
  \begin{tabular*}{\columnwidth}{@{\extracolsep{\fill}}lccc@{}}
    \toprule
    Setting / Method & BAcc$\uparrow$ & Risk$\downarrow$ & Cov. \\
    \midrule
    \multicolumn{4}{l}{\textit{A. Cross-VLM Backbone Transfer on xBD-SoCal Test at Cov.=$\approx$80.0\%, Risk Err.}} \\
    Qwen3-VL-8B~\cite{bai2025qwen3vl}, No Gate & 0.8883 & 0.1357 & 100.0\% \\
    Qwen3-VL-8B, Answer Confidence        & 0.9308 & 0.0774 & 80.0\% \\
    \textbf{Qwen3-VL-8B + CLEG-A}         & \textbf{0.9575} & \textbf{0.0439} & 80.0\% \\
    InternVL3.5-8B~\cite{wang2025internvl35}, No Gate & 0.8596 & 0.1658 & 100.0\% \\
    InternVL3.5-8B, Answer Confidence     & 0.8866 & 0.1276 & 80.0\% \\
    \textbf{InternVL3.5-8B + CLEG-A}      & \textbf{0.9250} & \textbf{0.0774} & 80.0\% \\
    \midrule
    \multicolumn{4}{l}{\textit{B. Cross-Dataset ESD Transfer, Source Germany, Risk Unsafe}} \\
    SpaceNet-8 Louisiana Bldg / Road      & 0.9550 / 0.9566 & 0.0361 / 0.0397 & -- \\
    LoveDA Urban--Rural Benchmark         & 0.6491 & 0.0000 & 55.75\% \\
    \midrule
    \multicolumn{4}{l}{\textit{C. Zero-Shot Cross-Event Transfer, Source xBD-Dev, Risk All-claim Err.}} \\
    xBD-Harvey, No Gate / Confidence      & 0.6948 / 0.7175 & 0.3000 / 0.2200 & 100.0 / 80.0\% \\
    \textbf{xBD-Harvey + CLEG-A}          & \textbf{0.7698} & \textbf{0.1900} & 80.0\% \\
    xBD-Matthew, No Gate / Confidence     & 0.6495 / 0.6709 & 0.3554 / 0.2651 & 100.0 / 80.0\% \\
    \textbf{xBD-Matthew + CLEG-A}         & \textbf{0.6871} & \textbf{0.2530} & 80.0\% \\
    \bottomrule
  \end{tabular*}
\end{table}

%-------------------------------------------------------------------------
\section{Discussion}

\paragraph{Decoupling Answer Generation from Submission Admission.}
CLEG separates \emph{what answer to propose} from \emph{whether that answer is eligible for submission}. The frozen VLM still predicts \texttt{YES}/\texttt{NO}, while CLEG audits verifiable local evidence inside the aperture to retain or downgrade the verdict. This directly matches the asymmetric burdens of \texttt{YES} and \texttt{NO}: one clear positive witness versus complete aperture observation, allowing domain adaptation via LoRA without compromising evidence gating.

\paragraph{Aperture Scale and Asymmetric Risk.}
As the verification radius expands, candidate entities disperse further from the anchor. Retaining only the nearest 4 candidates in the 283-D ablation confines auditing near the center and leaves entities at 42--71\,m unchecked, causing \texttt{NO} predictions to mistake unobserved outer candidates for true negatives while \texttt{YES} predictions err conservatively toward abstention. Expanding to $K=32$ with 60-D ACWS restores outer-ring visibility auditing, explaining the $+35\%$ jump in $40 \to 80\,\text{m}$ cross-scale ranking.

\paragraph{Threshold Calibration and Auditable Deployment.}
Locking $\tau$ on dev out-of-fold scores lets dispatchers trade off human-review load against residual error without retraining, while unsupervised block-level median--IQR alignment preserves conservative abstention under domain shifts such as LoveDA. Through distillation, CLEG compresses aperture auditing into post-event-only inputs while logging every aperture, candidate set, ACWS vector, score, and threshold for instance-level traceability. Claims whose aperture evidence remains unobservable are routed to UNKNOWN for human inspection. Future work will explore online map completion, density-adaptive apertures, and multi-sensor fusion.

%-------------------------------------------------------------------------
\section{Conclusion}

We formalized \emph{evidence-deficient answering} in spatial-claim VQA and proposed \textbf{CLEG}, decoupling answer generation from claim-level evidence auditing via ClaimZoom, ACWS, and a one-way gate: \texttt{YES} requires a visible positive witness, \texttt{NO} requires aperture completeness, and insufficient evidence falls back to \texttt{UNKNOWN}. Across SpaceNet-8, xBD, and unseen disasters, CLEG cuts xBD-SoCal error by $\sim$43\% at matched coverage, and single-temporal \textbf{CLEG-Student} reaches 95.24\% BAcc without pre-event imagery or maps. By empowering VLMs to ``acknowledge ignorance rather than fabricate answers'' under insufficient evidence, CLEG establishes a reliable foundation poised to benefit diverse downstream tasks such as object detection and image segmentation across remote sensing and general computer vision.\looseness=-1
\section*{LLM Usage Statement}
The core research ideas, problem formulation, CLEG framework design, experimental evaluation, and scientific analysis presented in this paper were carried out independently by the authors. During preparation, general-purpose large language models including OpenAI ChatGPT/Codex, Google Gemini, and DeepSeek were used as productivity and writing aids. Specifically, we used these tools to assist with literature search for related work, translate the initial draft into English, improve grammatical fluency and readability, and condense the prose so that the paper fits the conference page limit cleanly.

We also used these models to help identify bugs in experimental code, handle routine LaTeX typesetting and compilation issues, and summarize intermediate experiment logs. All original references cited in the literature review were read and verified directly by the authors. All quantitative results, figures, mathematical formulations, and citations in the paper originate from the authors' own experiments and manual verification. We carefully reviewed all language-edited text to ensure that it accurately conveys the original technical meaning, and we take full responsibility for the content and accuracy of the final paper.

{
\small
\bibliographystyle{ieeenat_fullname}
\bibliography{references}

@inproceedings{antol2015vqa,
  title={{VQA}: Visual Question Answering},
  author={Antol, Stanislaw and Agrawal, Aishwarya and Lu, Jiasen and Mitchell, Margaret and Batra, Dhruv and Zitnick, C. Lawrence and Parikh, Devi},
  booktitle={Proceedings of the IEEE International Conference on Computer Vision (ICCV)},
  pages={2425--2433},
  year={2015}
}

@inproceedings{gupta2019creating,
  title={Creating {xBD}: A Dataset for Assessing Building Damage from Satellite Imagery},
  author={Gupta, Ritwik and Goodman, Bryce and Patel, Nirav and Hosfelt, Ricky and Sajeev, Sandra and Heim, Eric and Doshi, Jigar and Lucas, Keane and Choset, Howie and Gaston, Matthew},
  booktitle={Proceedings of the IEEE/CVF Conference on Computer Vision and Pattern Recognition Workshops (CVPRW)},
  pages={10--17},
  year={2019}
}

@inproceedings{wang2021loveda,
  title={{LoveDA}: A Remote Sensing Land-Cover Dataset for Domain Adaptive Semantic Segmentation},
  author={Wang, Junjue and Zheng, Zhuo and Ma, Ailong and Lu, Xiaoyan and Zhong, Yanfei},
  booktitle={Proceedings of the Neural Information Processing Systems Track on Datasets and Benchmarks},
  volume={1},
  year={2021}
}

@article{aybar2022cloudsen12,
  title={{CloudSEN12}, a Global Dataset for Semantic Understanding of Cloud and Cloud Shadow in {Sentinel-2}},
  author={Aybar, Cesar and Ysuhuaylas, Luis and Loja, Jhomira and Gonzales, Karen and Herrera, Fernando and Bautista, Lesly and Yali, Roy and Flores, Angie and Diaz, Lissette and Cuenca, Nicole and Espinoza, Wendy and Prudencio, Fernando and Llactayo, Valeria and Montero, David and Sudmanns, Martin and Tiede, Dirk and Mateo-Garc{\'\i}a, Gonzalo and G{\'o}mez-Chova, Luis},
  journal={Scientific Data},
  volume={9},
  pages={782},
  year={2022}
}

@article{rahnemoonfar2021floodnet,
  title={{FloodNet}: A High Resolution Aerial Imagery Dataset for Post Flood Scene Understanding},
  author={Rahnemoonfar, Maryam and Chowdhury, Tashnim and Sarkar, Argho and Varshney, Debvrat and Yari, Masoud and Murphy, Robin Roberson},
  journal={IEEE Access},
  volume={9},
  pages={89644--89654},
  year={2021}
}

@inproceedings{geifman2017selective,
  title={Selective Classification for Deep Neural Networks},
  author={Geifman, Yonatan and El-Yaniv, Ran},
  booktitle={Advances in Neural Information Processing Systems (NeurIPS)},
  pages={4878--4887},
  year={2017}
}

@inproceedings{li2023evaluating,
  title={Evaluating Object Hallucination in Large Vision-Language Models},
  author={Li, Yifan and Du, Yifan and Zhou, Kun and Wang, Jinpeng and Zhao, Wayne Xin and Wen, Ji-Rong},
  booktitle={Proceedings of the Conference on Empirical Methods in Natural Language Processing (EMNLP)},
  pages={292--305},
  year={2023}
}

@article{liu2026recap,
  title={{RECAP}: Relation Evidence Calibration for Detecting Spatial Relation Hallucinations in Vision-Language Models},
  author={Liu, Feixiang and Qiu, Qiang and Li, Qingyang and Xu, Hui},
  journal={arXiv preprint arXiv:2609.26093},
  year={2026}
}

@inproceedings{kotte2026evict,
  title={{EVICT}: Evidence-Sufficiency Verification via Counterfactual Dropout for Visually-Grounded Selective Question Answering},
  author={Kotte, Varun},
  booktitle={Proceedings of the IEEE/CVF Conference on Computer Vision and Pattern Recognition Workshops (CVPRW)},
  pages={11251--11259},
  year={2026}
}

@inproceedings{srinivasan2024selective,
  title={Selective ``Selective Prediction'': Reducing Unnecessary Abstention in Vision-Language Reasoning},
  author={Srinivasan, Tejas and Hessel, Jack and Gupta, Tanmay and Lin, Bill Yuchen and Choi, Yejin and Thomason, Jesse and Chandu, Khyathi},
  booktitle={Findings of the Association for Computational Linguistics: ACL 2024},
  pages={12935--12948},
  year={2024},
  doi={10.18653/v1/2024.findings-acl.767}
}

@inproceedings{zheng2025reefknot,
  title={{Reefknot}: A Comprehensive Benchmark for Relation Hallucination Evaluation, Analysis and Mitigation in Multimodal Large Language Models},
  author={Zheng, Kening and Chen, Junkai and Yan, Yibo and Zou, Xin and Zhou, Huiyu and Hu, Xuming},
  booktitle={Findings of the Association for Computational Linguistics: ACL 2025},
  pages={6193--6212},
  year={2025},
  doi={10.18653/v1/2025.findings-acl.322}
}

@inproceedings{hansch2022spacenet8,
  title={{SpaceNet 8} - The Detection of Flooded Roads and Buildings},
  author={H{\"a}nsch, Ronny and Arndt, Jacob and Lunga, Dalton and Gibb, Matthew and Pedelose, Tyler and Boedihardjo, Arnold and Petrie, Desiree and Bacastow, Todd M.},
  booktitle={Proceedings of the IEEE/CVF Conference on Computer Vision and Pattern Recognition Workshops (CVPRW)},
  pages={1472--1480},
  year={2022}
}

@article{lobry2020rsvqa,
  title={{RSVQA}: Visual Question Answering for Remote Sensing Data},
  author={Lobry, Sylvain and Marcos, Diego and Murray, Jesse and Tuia, Devis},
  journal={IEEE Transactions on Geoscience and Remote Sensing},
  volume={58},
  number={12},
  pages={8555--8566},
  year={2020}
}

@inproceedings{kuckreja2024geochat,
  title={{GeoChat}: Grounded Large Vision-Language Model for Remote Sensing},
  author={Kuckreja, Kartik and Danish, Muhammad Sohail and Naseer, Muzammal and Das, Abhijit and Khan, Salman and Khan, Fahad Shahbaz},
  booktitle={Proceedings of the IEEE/CVF Conference on Computer Vision and Pattern Recognition (CVPR)},
  pages={27831--27840},
  year={2024}
}

@inproceedings{xia2018dota,
  title={{DOTA}: A Large-Scale Dataset for Object Detection in Aerial Images},
  author={Xia, Gui-Song and Bai, Xiang and Ding, Jian and Zhu, Zhen and Belongie, Serge and Luo, Jiebo and Datcu, Mihai and Pelillo, Marcello and Zhang, Liangpei},
  booktitle={Proceedings of the IEEE Conference on Computer Vision and Pattern Recognition (CVPR)},
  pages={3974--3983},
  year={2018}
}

@article{chen2025bright,
  title={{BRIGHT}: A Globally Distributed Multimodal Building Damage Assessment Dataset with Very-High-Resolution for All-Weather Disaster Response},
  author={Chen, Hongruixuan and Song, Jian and Dietrich, Olivier and Broni-Bediako, Clifford and Xuan, Weihao and Wang, Junjue and Shao, Xinlei and Wei, Yimin and Xia, Junshi and Lan, Cuiling and Schindler, Konrad and Yokoya, Naoto},
  journal={Earth System Science Data},
  volume={17},
  pages={6217--6253},
  year={2025}
}

@inproceedings{guan2024hallusionbench,
  title={{HallusionBench}: An Advanced Diagnostic Suite for Entangled Language Hallucination and Visual Illusion in Large Vision-Language Models},
  author={Guan, Tianrui and Liu, Fuxiao and Wu, Xiyang and Xian, Ruiqi and Li, Zongxia and Liu, Xiaoyu and Wang, Xijun and Chen, Lichang and Huang, Furong and Yacoob, Yaser and Manocha, Dinesh and Zhou, Tianyi},
  booktitle={Proceedings of the IEEE/CVF Conference on Computer Vision and Pattern Recognition (CVPR)},
  pages={14375--14385},
  year={2024}
}

@inproceedings{liu2023groundingdino,
  title={{Grounding DINO}: Marrying {DINO} with Grounded Pre-Training for Open-Set Object Detection},
  author={Liu, Shilong and Zeng, Zhaoyang and Ren, Tianhe and Li, Feng and Zhang, Hao and Yang, Jie and Jiang, Qing and Li, Chunyuan and Yang, Jianwei and Su, Hang and Zhu, Jun and Zhang, Lei},
  booktitle={Proceedings of the European Conference on Computer Vision (ECCV)},
  pages={38--55},
  publisher={Springer},
  year={2024},
  doi={10.1007/978-3-031-72970-6_3}
}

@inproceedings{kirillov2023segment,
  title={Segment Anything},
  author={Kirillov, Alexander and Mintun, Eric and Ravi, Nikhila and Mao, Hanzi and Rolland, Chloe and Gustafson, Laura and Xiao, Tete and Whitehead, Spencer and Berg, Alexander C. and Lo, Wan-Yen and Doll{\'a}r, Piotr and Girshick, Ross},
  booktitle={Proceedings of the IEEE/CVF International Conference on Computer Vision (ICCV)},
  pages={4015--4026},
  year={2023}
}

@inproceedings{ke2017lightgbm,
  title={{LightGBM}: A Highly Efficient Gradient Boosting Decision Tree},
  author={Ke, Guolin and Meng, Qi and Finley, Thomas and Wang, Taifeng and Chen, Wei and Ma, Weidong and Ye, Qiwei and Liu, Tie-Yan},
  booktitle={Advances in Neural Information Processing Systems (NeurIPS)},
  pages={3146--3154},
  year={2017}
}

@inproceedings{dettmers2023qlora,
  title={{QLoRA}: Efficient Finetuning of Quantized {LLMs}},
  author={Dettmers, Tim and Pagnoni, Artidoro and Holtzman, Ari and Zettlemoyer, Luke},
  booktitle={Advances in Neural Information Processing Systems (NeurIPS)},
  pages={10088--10115},
  year={2023}
}

@inproceedings{hu2022lora,
  title={{LoRA}: Low-Rank Adaptation of Large Language Models},
  author={Hu, Edward J. and Shen, Yelong and Wallis, Phillip and Allen-Zhu, Zeyuan and Li, Yuanzhi and Wang, Shean and Wang, Lu and Chen, Weizhu},
  booktitle={Proceedings of the International Conference on Learning Representations (ICLR)},
  year={2022}
}

@inproceedings{guo2017calibration,
  title={On Calibration of Modern Neural Networks},
  author={Guo, Chuan and Pleiss, Geoff and Sun, Yu and Weinberger, Kilian Q.},
  booktitle={Proceedings of the International Conference on Machine Learning (ICML)},
  pages={1321--1330},
  year={2017}
}

@inproceedings{radford2021clip,
  title={Learning Transferable Visual Models From Natural Language Supervision},
  author={Radford, Alec and Kim, Jong Wook and Hallacy, Chris and Ramesh, Aditya and Goh, Gabriel and Agarwal, Sandhini and Sastry, Girish and Askell, Amanda and Mishkin, Pamela and Clark, Jack and Krueger, Gretchen and Sutskever, Ilya},
  booktitle={Proceedings of the International Conference on Machine Learning (ICML)},
  pages={8748--8763},
  year={2021}
}

@article{bai2025qwen3vl,
  title={{Qwen3-VL} Technical Report},
  author={Bai, Shuai and Cai, Yuxuan and Chen, Ruizhe and Chen, Keqin and Chen, Xionghui and Cheng, Zesen and Deng, Lianghao and Ding, Wei and others},
  journal={arXiv preprint arXiv:2511.21631},
  year={2025}
}

@article{wang2025internvl35,
  title={{InternVL3.5}: Advancing Open-Source Multimodal Models in Versatility, Reasoning, and Efficiency},
  author={Wang, Weiyun and Gao, Zhangwei and Gu, Lixin and Pu, Hengjun and Cui, Long and Wei, Xingguang and Liu, Zhaoyang and Jing, Linglin and Ye, Shenglong and Shao, Jie and others},
  journal={arXiv preprint arXiv:2508.18265},
  year={2025}
}

@article{roberts2017cross,
  title={Cross-Validation Strategies for Data with Temporal, Spatial, Hierarchical, or Phylogenetic Structure},
  author={Roberts, David R. and Bahn, Volker and Ciuti, Simone and Boyce, Mark S. and Elith, Jane and Guillera-Arroita, Gurutzeta and Hauenstein, Severin and Lahoz-Monfort, Jos{\'e} J. and Schr{\"o}der, Boris and Thuiller, Wilfried and others},
  journal={Ecography},
  volume={40},
  number={8},
  pages={913--929},
  year={2017}
}

@article{blaschke2010object,
  title={Object Based Image Analysis for Remote Sensing},
  author={Blaschke, Thomas},
  journal={ISPRS Journal of Photogrammetry and Remote Sensing},
  volume={65},
  number={1},
  pages={2--16},
  year={2010}
}

@inproceedings{guo2024skysense,
  title={{SkySense}: A Multi-Modal Remote Sensing Foundation Model Towards Universal Interpretation for Earth Observation Imagery},
  author={Guo, Xin and Lao, Jiangwei and Dang, Bo and Zhang, Yingying and Yu, Lei and Ru, Lixiang and Zhong, Liheng and Huang, Ziyuan and Wu, Kang and Hu, Dingxiang and He, Huimei and Wang, Jian and Chen, Jingdong and Yang, Ming and Zhang, Yongjun and Li, Yansheng},
  booktitle={Proceedings of the IEEE/CVF Conference on Computer Vision and Pattern Recognition (CVPR)},
  pages={27672--27683},
  year={2024}
}

@inproceedings{zaheer2017deepsets,
  title={Deep Sets},
  author={Zaheer, Manzil and Kottur, Satwik and Ravanbakhsh, Siamak and Poczos, Barnabas and Salakhutdinov, Ruslan R. and Smola, Alexander J.},
  booktitle={Advances in Neural Information Processing Systems (NeurIPS)},
  pages={3391--3401},
  year={2017}
}

@inproceedings{lee2019settransformer,
  title={Set Transformer: A Framework for Attention-Based Permutation-Invariant Neural Networks},
  author={Lee, Juho and Lee, Yoonho and Kim, Jungtaek and Kosiorek, Adam and Choi, Seungjin and Teh, Yee Whye},
  booktitle={Proceedings of the International Conference on Machine Learning (ICML)},
  volume={97},
  pages={3744--3753},
  year={2019}
}

@article{he2015spatial,
  title={Spatial Pyramid Pooling in Deep Convolutional Networks for Visual Recognition},
  author={He, Kaiming and Zhang, Xiangyu and Ren, Shaoqing and Sun, Jian},
  journal={IEEE Transactions on Pattern Analysis and Machine Intelligence},
  volume={37},
  number={9},
  pages={1904--1916},
  year={2015}
}

@inproceedings{li2023lsknet,
  title={Large Selective Kernel Network for Remote Sensing Object Detection},
  author={Li, Yuxuan and Hou, Qibin and Zheng, Zhaohui and Cheng, Ming-Ming and Yang, Jian and Li, Xiang},
  booktitle={Proceedings of the IEEE/CVF International Conference on Computer Vision (ICCV)},
  pages={16794--16805},
  year={2023}
}

@article{hall1991radiometric,
  title={Radiometric Rectification: Toward a Common Radiometric Response Among Multidate, Multisensor Images},
  author={Hall, Forrest G. and Strebel, Donald E. and Nickeson, Jaime E. and Goetz, Scott J.},
  journal={Remote Sensing of Environment},
  volume={35},
  number={1},
  pages={11--27},
  year={1991}
}

@article{wolpert1992stacked,
  title={Stacked Generalization},
  author={Wolpert, David H.},
  journal={Neural Networks},
  volume={5},
  number={2},
  pages={241--259},
  year={1992}
}

@inproceedings{wu2024vstar,
  title={{V*}: Guided Visual Search as a Core Mechanism in Multimodal {LLMs}},
  author={Wu, Penghao and Xie, Saining},
  booktitle={Proceedings of the IEEE/CVF Conference on Computer Vision and Pattern Recognition (CVPR)},
  pages={13084--13094},
  year={2024}
}

@inproceedings{khan2024consistency,
  title={Consistency and Uncertainty: Identifying Unreliable Responses From Black-Box Vision-Language Models for Selective Visual Question Answering},
  author={Khan, Zaid and Fu, Yun},
  booktitle={Proceedings of the IEEE/CVF Conference on Computer Vision and Pattern Recognition (CVPR)},
  pages={10854--10863},
  year={2024}
}

@inproceedings{angelopoulos2024conformal,
  title={Conformal Risk Control},
  author={Angelopoulos, Anastasios N. and Bates, Stephen and Fisch, Adam and Lei, Lihua and Schuster, Tal},
  booktitle={Proceedings of the International Conference on Learning Representations (ICLR)},
  year={2024}
}

@inproceedings{qi2026smokebench,
  title={{SmokeBench}: Evaluating Multimodal Large Language Models for Wildfire Smoke Detection},
  author={Qi, Tianye and Li, Weihao and Barnes, Nick},
  booktitle={Proceedings of the IEEE/CVF Winter Conference on Applications of Computer Vision (WACV)},
  pages={1043--1053},
  year={2026}
}

@inproceedings{li2026geocot,
  title={{GeoCoT}: Towards Reliable Remote Sensing Reasoning with Manifold Perspective},
  author={Li, Daixun and Li, Zirui and He, Sibo and Tian, Jiayun and Cao, Mingxiang and Xie, Weiying and Wang, Yunke and Zhang, Xin and Zhang, Yusi and Li, Yunsong and Xu, Chang and Fang, Leyuan},
  booktitle={Proceedings of the IEEE/CVF Conference on Computer Vision and Pattern Recognition (CVPR)},
  pages={20575--20585},
  year={2026}
}

@inproceedings{hou2026vesrft,
  title={{VES-RFT}: Rewarding Visual Evidence Sensitivity to Mitigate Hallucinations in Large Vision-Language Models},
  author={Hou, Xuehe and Li, Wenshuo and Li, Yali and Shu, Han and Wang, Yuan and Chen, Xinghao and Wang, Shengjin},
  booktitle={Proceedings of the IEEE/CVF Conference on Computer Vision and Pattern Recognition (CVPR)},
  pages={4168--4177},
  year={2026}
}

@inproceedings{kogilathota2026halp,
  title={{HALP}: Detecting Hallucinations in Vision-Language Models without Generating a Single Token},
  author={Kogilathota, Sai Akhil and Vallabha E G, Sripadha and Sun, Luzhe and Zhou, Jiawei},
  booktitle={Proceedings of the 19th Conference of the European Chapter of the Association for Computational Linguistics (Volume 1: Long Papers)},
  pages={6067--6085},
  year={2026},
  doi={10.18653/v1/2026.eacl-long.287}
}

@article{zhang2026seeing,
  title={Seeing Isn't Knowing: Do {VLMs} Know When Not to Answer Spatial Questions (and Why)?},
  author={Zhang, Yue and Wang, Zun and Lin, Han and Bitton, Yonatan and Szpektor, Idan and Bansal, Mohit},
  journal={arXiv preprint arXiv:2605.30557},
  year={2026}
}

@article{madhusudhan2026knowing,
  title={Knowing When Not to Answer: Evaluating Abstention in Multimodal Reasoning Systems},
  author={Madhusudhan, Nishanth and Yadav, Vikas and Lacoste, Alexandre},
  journal={arXiv preprint arXiv:2604.14799},
  year={2026}
}

@inproceedings{zhang2026geovis,
  title={{GeoViS}: Geospatially Rewarded Visual Search for Remote Sensing Visual Grounding},
  author={Zhang, Peirong and Zhang, Yidan and Xu, Luxiao and Lin, Jinliang and Guo, Zonghao and Wang, Fengxiang and Yang, Xue and Wei, Kaiwen and Wang, Lei},
  booktitle={Proceedings of the IEEE Conference on Computer Vision and Pattern Recognition (CVPR)},
  pages={14335--14345},
  year={2026}
}

@inproceedings{liu2026zoomearth,
  title={{ZoomEarth}: Active Perception for Ultra-High-Resolution Geospatial Vision-Language Tasks},
  author={Liu, Ruixun and Fu, Bowen and Song, Jiayi and Li, Kaiyu and Li, Wanchen and Xue, Lanxuan and Qiao, Hui and Zhang, Weizhan and Meng, Deyu and Cao, Xiangyong},
  booktitle={Proceedings of the IEEE/CVF Conference on Computer Vision and Pattern Recognition (CVPR)},
  pages={34877--34888},
  year={2026}
}
}

\end{document}